\documentclass[conference]{IEEEtran}
\IEEEoverridecommandlockouts
\usepackage{capt-of}

\usepackage{times}
\usepackage{amsmath,amssymb}
\usepackage{graphicx}
\usepackage{booktabs}
\usepackage[numbers,sort&compress]{natbib}
\usepackage{multicol}
\usepackage[bookmarks=true,hidelinks]{hyperref}
\usepackage[table]{xcolor}
\usepackage{booktabs,tabularx}

\newcommand{\ourmethod}{BodyHarness}

\title{\ourmethod: An Efficient Path Toward General-Purpose Humanoid Autonomy}%

\author{Zhen Yang$^{1,2}$ \quad Peizhong Ge$^{2}$\quad Muzi Wang$^{1,2}$ \quad Yihan Fang$^{1,2}$ \quad Ruixiang Wang$^{1,2}$ \quad Hengyan Liu$^{1,2}$ \\
 Yuxin Tian$^{1,2}$ \quad Hai Zhang$^{3}$ \quad Haochen Song$^{1}$ \quad Yabin Zhang$^{4}$   \quad Kui Jia$^{1,2}$\\
\\
$^1$ The Chinese University of Hong Kong, Shenzhen \quad
$^2$ DexForce Technology Co., Ltd.\\
$^3$ The University of Hong Kong\quad
$^4$ Harbin Institute of Technology, Shenzhen

}

\IEEEaftertitletext{%
  \noindent\begin{minipage}{\textwidth}
    \centering
    \includegraphics[width=0.95\linewidth]{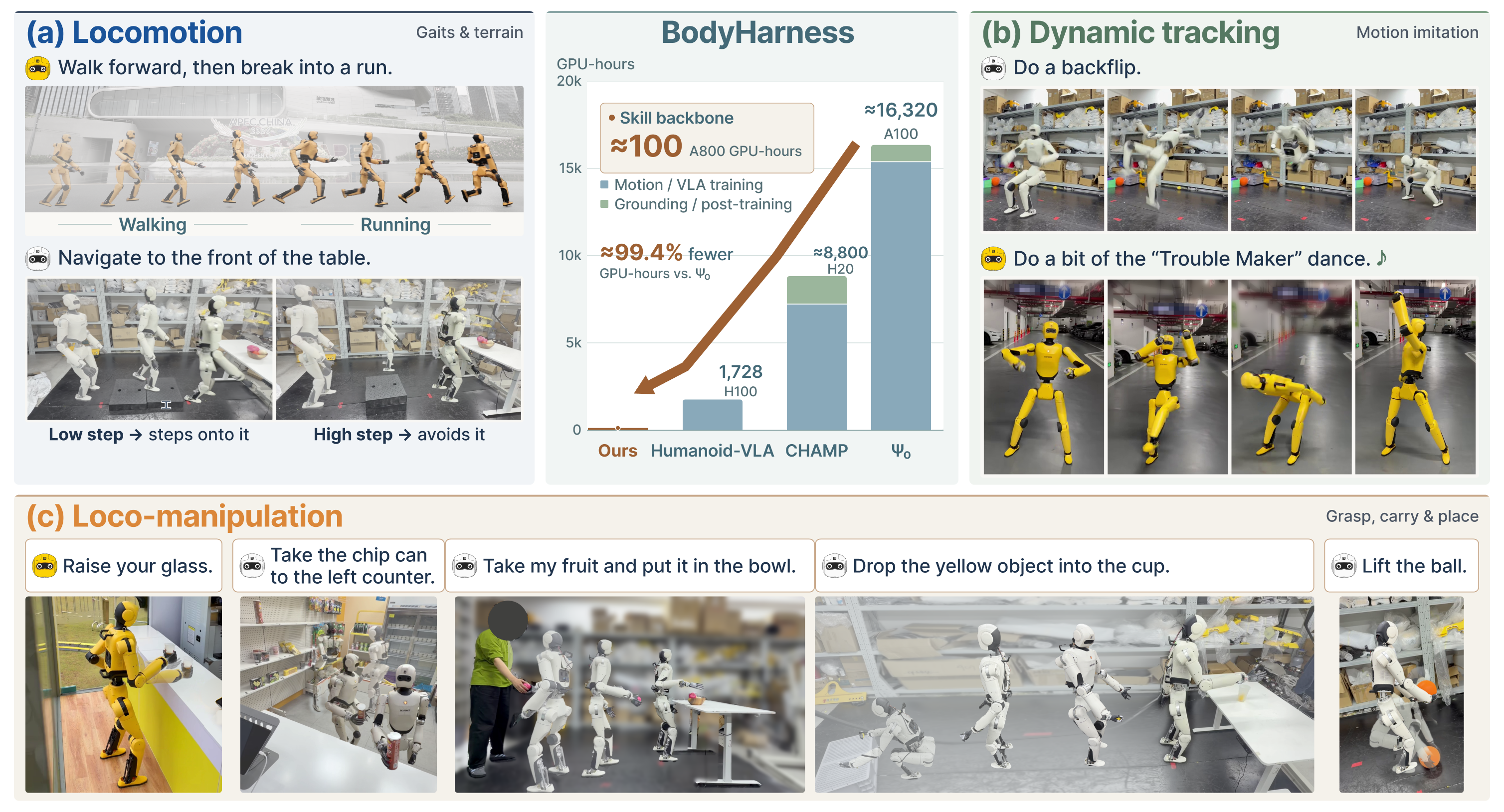}\par
    \captionof{figure}{\textbf{\ourmethod{} performs diverse real-world humanoid tasks spanning locomotion, dynamic tracking, and loco-manipulation.}
A single pretrained vision-language model selects and sequences motor skills in response to language instructions.
The robots (a) switch gaits, climb low steps, and bypass high ones, (b) perform a backflip and a dance, and (c) fetch objects, take fruit from a person and place it in a bowl, and lift a ball with both hands.
The center panel compares reported compute for the shared-policy training stages shown, including approximately 100 A800 GPU-hours for our skill backbone.}
    \label{fig:fig1}
  \end{minipage}\par\medskip
}

\begin{document}
\maketitle
\begin{abstract}

Enabling humanoid robots to perform diverse real-world tasks autonomously often requires carefully designed control hierarchies and large-scale model training, making it costly to deploy these capabilities on new humanoid embodiments.
Building on the perception and planning capabilities of pretrained vision-language models (VLMs), we introduce \ourmethod{}, a simple, unified two-level framework that pairs a pretrained VLM with efficiently trained motor experts  for diverse whole-body tasks.
Given an instruction and the current observation, the VLM identifies task-relevant objects, decomposes the task into subgoals, and invokes a motor expert for each subgoal with arguments grounded in the scene.
These experts share a pretrained generative controller backbone and learn their skills through lightweight task-specific adapters, which are efficiently trained using  rollouts in a differentiable world model.
For subtasks that require precise execution, \ourmethod{}  uses the same world model to preview the expert’s proposed motion, allowing the VLM to revise selected motor tokens before the robot acts.
Our \ourmethod{} achieves success rates of  96.7\% and 85\% on simulation benchmarks and real-world tasks, respectively.
With only 100 A800 GPU-hours to train its motor experts, \ourmethod{} offers a practical path to whole-body autonomy on new humanoid embodiments.

\end{abstract}

\section{Introduction}

Given the instruction ``Bring me the chips on the table,'' a humanoid robot must locate the bag and decide where to stand for a stable grasp. As it approaches the table, picks up the bag, and carries it back to the user, the robot uses visual and proprioceptive feedback to adjust its steps, posture, and hand placement. Linking task-level planning with feedback-driven whole-body control across a wide range of real-world tasks remains a central challenge for humanoid autonomy.

Recent approaches address this challenge with hierarchical architectures. In Helix~02, S2 handles high-level reasoning and planning, S1 generates whole-body joint targets, and S0 tracks them~\citep{helix02}. Even before task-specific adaptation, training a shared policy can require thousands of GPU-hours (Fig.~\ref{fig:fig1}). Humanoid-VLA uses 1,728 H100 GPU-hours to train its motion-generation model~\citep{humanoidvla}. CHAMP uses approximately 8,800 H20 GPU-hours for motion pretraining and action grounding~\citep{champ}, while $\Psi_0$ uses approximately 16,320 A100 GPU-hours for VLA pretraining and action-expert post-training~\citep{psi0}. Can we build a general-purpose humanoid system with a smaller training budget?

To address this question, we introduce \ourmethod{}, a framework for general-purpose humanoid autonomy that combines a pretrained vision-language model (VLM) with motor experts trained using only 100 A800 GPU-hours.
Given an instruction and the current observation, the VLM identifies task-relevant objects and decomposes the task into subgoals. For each subgoal, it invokes the appropriate motor expert with arguments grounded in the scene, such as a target grasping position. The experts share a single imagination-trained Generative Pre-trained Controller (iGPC) backbone that learns through fast rollouts in a differentiable world model fitted to logged trajectories. 
The pretrained backbone enables efficient learning of new skills through lightweight task-specific adapters. For subtasks that require precise execution, \ourmethod{} uses the same world model to preview the expert's proposed motion. The VLM evaluates the previewed outcome against the subgoal and revises selected motor tokens before execution, supporting delicate or high-risk operations.

We evaluate \ourmethod{} on simulation benchmarks and real-world tasks, achieving success rates of 96.7\% and 85\%, respectively. 
On the five selected SIMPLE tasks, our method achieved a meantask success rate of 99.3\%, compared with 21.4\% for GPC. For grasps requiring precise operation, action refinement improves the success rate from 35\% to 85\%.
We summarize our contributions as follows:
\begin{itemize}
    \item We introduce \ourmethod{}, a simple, training-efficient harness framework for humanoid whole-body autonomy. A pretrained VLM selects and invokes motor experts through a common skill interface, with a total training budget of 100 A800 GPU-hours for the experts.

    \item We develop iGPC to train a shared motor backbone and its task-specific adapters through fast rollouts in a differentiable world model learned from logged trajectories. 

    \item We introduce optional action refinement for tasks requiring precise manipulation. Before execution, the VLM uses the same world model to preview an expert's proposed motion and revises selected motor tokens to better achieve the subgoal in a training-free manner.

    \item \ourmethod{} achieves success rates of 96.7\% and 85\% on simulation and real-world tasks, respectively.
\end{itemize}

\vspace{-0.1cm}
\section{Related Work}
\label{sec:related-work}

\vspace{0.15cm}
\noindent\textbf{Humanoid Whole-Body Autonomy Systems.}
Existing humanoid autonomy systems connect high-level planning to whole-body control by translating task plans into skill calls \cite{being0}, body-part commands \citep{hitch}, or motion references \cite{halo,kino}. Being-0 trains a connector on annotated navigation data to translate a cloud model's plans into skill commands~\citep{being0}, while HITCH fine-tunes its VLM on teacher trajectories to issue body-part commands that a planner combines into whole-body references~\citep{hitch}. Cybo-Waiter executes subtasks by coordinating a locomotion policy with an upper-body manipulation controller~\citep{cybowaiter}. HALO uses keyframes to guide the synthesis of training motions~\citep{halo}, while KINO lets the VLM select keyframes from a predefined library during execution~\citep{kino}. In \ourmethod{}, a pretrained VLM directly invokes whole-body motor experts that share a generative controller backbone. 
Using rollouts in a differentiable world model, we train this backbone from scratch for a new humanoid embodiment and specialize it with lightweight task adapters.

\vspace{0.15cm}
\noindent\textbf{Motion Generation and Controller.}
Humanoid motion trackers can reproduce diverse reference motions, but autonomous execution also requires generating a motion suited to the current task~\citep{sonic,extreme_rgmt}. HALO pairs a learned motion generator with a whole-body tracker~\citep{halo}, while DreamControl uses generated reference motions to train a separate control policy for each task~\citep{dreamcontrol}. GPC integrates motion generation and control by learning to predict discrete motor tokens and decode them into actions, but learning its motor vocabulary requires extensive rollouts in a physics simulator~\citep{gpc}. Motivated by SuperMimic \citep{supermimic}, iGPC uses fast rollouts in a learned world model to train the shared controller. We reuse the same world model to train lightweight task adapters, reducing the cost of extending the pretrained controller to new skills.

\vspace{0.15cm}
\noindent\textbf{Action Refinement.}
Prior work uses execution feedback to monitor skills and trigger recovery~\citep{pgx,frames}, or predicted outcomes to rank and refine action proposals~\citep{latent_foresight,predictive}. For precise subtasks, \ourmethod{} previews the proposed motion in the same world model used to train its motor experts. Guided by this preview, the VLM revises the planed action before execution without additional training.

\vspace{-0.1cm}
\section{Method}

\begin{figure*}[t]
  \centering
  \includegraphics[width=\textwidth]{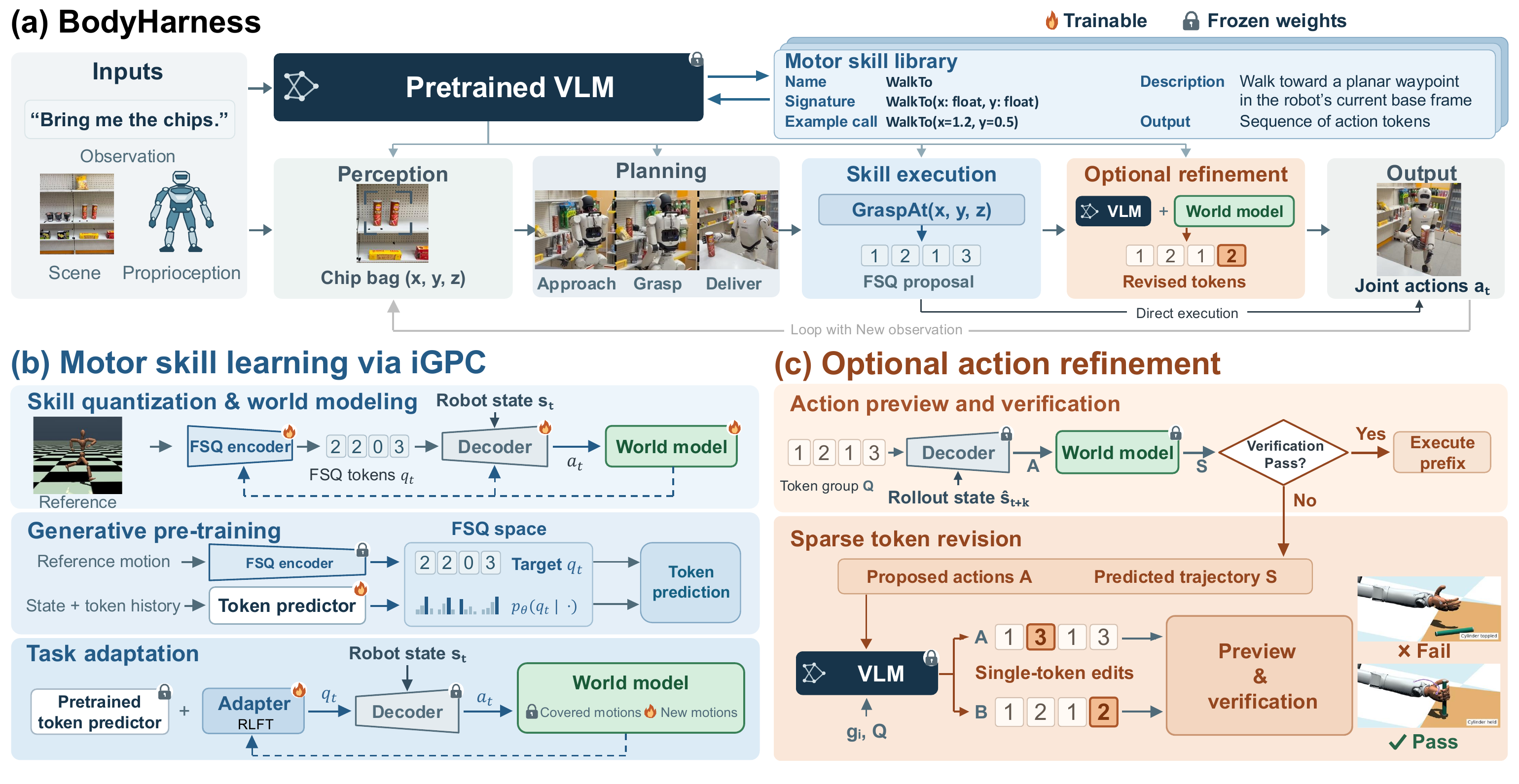}
  \vspace{-0.5cm}

\caption{\textbf{Overview of \ourmethod{}.}
\textbf{(a)} A pretrained VLM plans subgoals, invokes motor experts with scene-grounded arguments, and optionally refines their proposals.
\textbf{(b)} The iGPC experts learn through rollouts in a differentiable world model.
\textbf{(c)} For precise manipulation, the VLM uses previews from the same world model to revise selected motor tokens before execution.}

  \label{fig:method}
\end{figure*}

Given a natural-language task objective $g$, the observation and action history $h_t$, and the current observation $z_t$, our goal is to generate the humanoid robot's next action $a_t$:
\begin{equation}
    a_t = f(g,h_t,z_t).
\end{equation}

Existing systems use a hierarchy of models for planning, motion generation, and control~\citep{halo,helix02}, requiring carefully design and substantial training costs. We introduce \ourmethod{}, a simple harness in which a pretrained vision-language model (VLM) interprets the scene, plans subtasks, and invokes motor experts through a common skill interface.

\subsection{Overall BodyHarness Framework}

\ourmethod{} follows a regular workflow for perception, planning, and skill execution, with optional action refinement. 
Within this workflow, the VLM dynamically selects and invokes a motor expert for each subtask, as shown in Fig. \ref{fig:method}.

\vspace{0.15cm}
\noindent\textbf{Perception.}
Given the task objective $g$ and the current observation $z_t=(e_t,s_t)$, comprising environmental $e_t$ and proprioceptive observations $s_t$, the VLM extracts task-relevant scene information:
\begin{equation}
    p_t = \operatorname{Perception}(g,z_t).
\end{equation}

\vspace{0.15cm}
\noindent\textbf{Planning.}
The VLM plans an ordered sequence of subgoals using the task objective, the current scene information, and the skill library $\mathcal{L}$:
\begin{equation}
    (g^s_1,\ldots,g^s_N) = \operatorname{Plan}(g,p_t,\mathcal{L}).
\end{equation}
The skill descriptions and signatures in $\mathcal{L}$ guide the VLM to form subgoals that the available experts can execute. In the chips example, the plan is to approach the table, grasp the bag, return to the user, and hand it over. For each active subgoal $g^s_i$, the VLM selects a matching expert and supplies arguments from the latest $p_t$, such as a waypoint near the table for $\mathtt{WalkTo}(x_1,y_1)$.

\vspace{0.15cm}
\noindent\textbf{Skill execution.}
Each skill is implemented by an iGPC expert. The VLM invokes the expert through a common skill interface, supplying the arguments specified by the skill signature. For example, \texttt{WalkTo(x=1.2, y=0.5)} specifies a planar waypoint in the robot's current base frame, and the walking expert returns a sequence of action tokens for moving toward it. 
These iGPC experts are trained efficiently through rollouts in a differentiable world model, as detailed in Section~\ref{sec:igpc}.

\vspace{0.15cm}
\noindent\textbf{Optional action refinement.}
For subtasks that require precise motion, such as grasping, \ourmethod{} uses the same world model used for training to preview the expert's proposed motion. The VLM evaluates the predicted outcome against the subgoal and revises the action if needed. For other subtasks, such as walking, the robot executes the expert's proposal directly.
Section~\ref{sec:action-refinement} details the refinement procedure.

\begin{figure}
    \centering
    \includegraphics[width=0.98\linewidth]{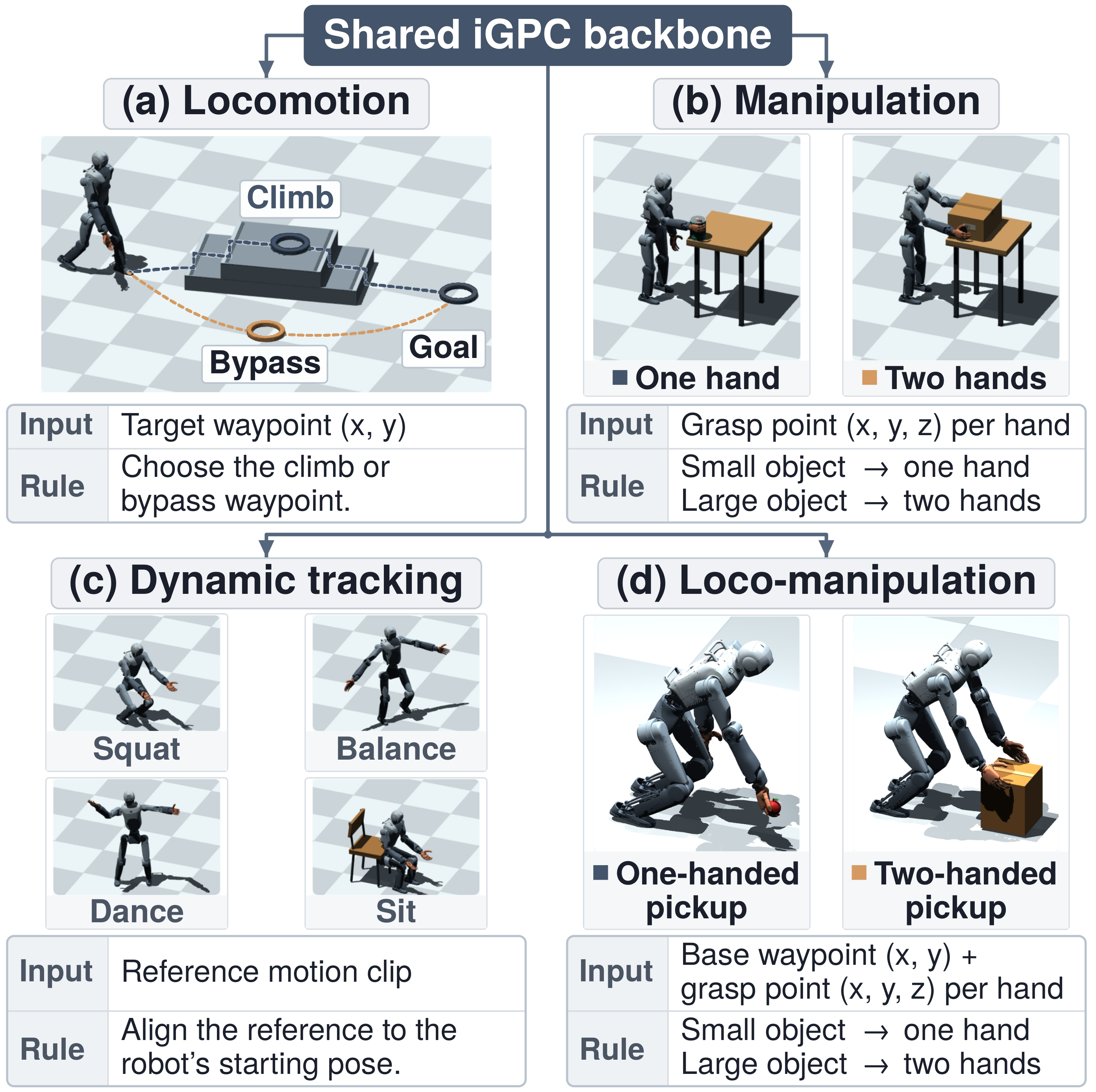}
    \vspace{-0.2cm} 
        \caption{Humanoid skills are efficiently learned based on a shared iGPC backbone. Panels (a)--(d) show locomotion, manipulation, dynamic motion tracking, and loco-manipulation, respectively.}
    \vspace{-0.2cm} 
    \label{fig:fig3}
\end{figure}

\subsection{Motor Skill Learning via iGPC} \label{sec:igpc}
Our skill library contains two types of motor experts learned with the iGPC pipeline. Reference-conditioned experts generate action tokens to track a supplied reference motion. Goal-conditioned experts generate action tokens with task arguments supplied by the VLM, such as a walking waypoint.

\vspace{0.15cm}
\noindent\textbf{Skill Quantization and World Modeling.}
Following GPC~\citep{gpc}, we train a motion tracking controller that encodes reference motions using finite scalar quantization (FSQ) \cite{fsq}. At control step $t$, let $s_t$ denote the current robot state and $m_{t:t+h}$ the reference motion sequence over a lookahead of $h$ steps. The encoder $f_{\mathrm{in}}$ maps this sequence to a discrete FSQ token vector $q_t$, and the decoder $f_{\mathrm{de}}$ combines $q_t$ with $s_t$ to produce the action $a_t$,
\begin{equation}
    q_t = f_{\mathrm{in}}(m_{t:t+h}),
    \qquad
    a_t = f_{\mathrm{de}}(s_t,q_t).
\end{equation}

The original GPC executes $a_t$ in a physics simulator and optimizes $f_{\mathrm{in}}$ and $f_{\mathrm{de}}$ based on how closely the resulting motion tracks the reference trajectory, whereas we use a differentiable world model $f_w$ to predict the motion efficiently and backpropagate the tracking loss through the rollout ~\citep{supermimic}.

Given the current state $s_t$, action $a_t$, reference state $m_t$, and simulation context $\xi$, the model predicts the next state $\widehat{s}_{t+1}$, reward $\widehat{r}_{t+1}$, observation $\widehat{\bar{o}}_t$, and termination probability $\widehat{d}_t$:
\begin{equation}
    \bigl(\widehat{s}_{t+1}, \widehat{r}_{t+1},
          \widehat{\bar{o}}_t, \widehat{d}_t\bigr)
    = f_w(s_t,a_t,m_t,\xi).
\end{equation}
We fit $f_w$ on eight-step windows of logged simulator trajectories. Each rollout starts from the logged state $\widehat{s}_0=s_0$ and advances using its own predicted states together with the logged actions and reference states. We minimize the prediction loss over the rollout:
\begin{equation}
\begin{aligned}
    \mathcal{L}_{\mathrm{WM}}
    = \mathbb{E}\sum_{j=0}^{7} \Bigl[
        &\lVert \widehat{s}_{j+1}-s_{j+1}\rVert_2^2
        + (\widehat{r}_{j+1}-r_{j+1})^2 \\
        &+ \lVert \widehat{\bar{o}}_j-\bar{o}_j\rVert_2^2
        + \mathrm{BCE}(\widehat{d}_j,d_j) \Bigr].
\end{aligned}
\end{equation}
Here, the expectation is over sampled windows, and $j$ indexes steps within a window. The unhatted quantities $s_{j+1}$, $r_{j+1}$, $\bar{o}_j$, and $d_j\in\{0,1\}$ are the logged next state, reward, observation, and termination label. We use binary cross-entropy ($\mathrm{BCE}$) for termination prediction and omit the loss term for any output computed analytically.

We alternate between updating the world model and the tracking controller. To update the controller, we generate actions from the predicted states and backpropagate the tracking loss through the world-model rollout.

\vspace{0.15cm}
\noindent\textbf{Generative Pre-training.}
Skill quantization yields a motion tracking controller that requires a reference motion as input. To generate motion without a reference at inference time, we train a GPT-style autoregressive token predictor $p_\theta$ on the FSQ token vectors produced by the encoder $f_{\mathrm{in}}$. At each control step $t$, the predictor estimates the probability of the target token vector $q_t$ given the current robot state $s_t$ and the preceding token vectors $q_{<t}$. We train the predictor by minimizing the negative log-likelihood
\begin{equation}
    \mathcal{L}_{\mathrm{pre}}(\theta)
    = -\mathbb{E}\!\left[\log p_\theta(q_t \mid s_t, q_{<t})\right],
\end{equation}
where the expectation is over control steps in the training trajectories. 
The pretrained controller learns a general motion prior that enables efficient adaptation to new skills from a few task-specific examples.

\vspace{0.15cm}
\noindent \textbf{Task Adaptation.}
To construct a motor expert, we keep the pretrained generative controller backbone frozen and train a task-specific CoLA adapter~\cite{gpc}.  When example motions are available, we can initialize the adapter through supervised fine-tuning on their tokens. In all cases, we optimize the adapter with PPO using the task-specific reward. For motions already covered by the world model, we keep the world model frozen during adaptation. For previously unseen motions, such as the manipulation motion generated with Kimodo \cite{kimodo}, we jointly update the world model and the predictor's adapter.

The VLM invokes each expert through the common skill interface, supplying required arguments, such as a target waypoint. Each new expert reuses the pretrained generative backbone and requires only a 30~MB task-specific adapter.

\subsection{Optional Action Refinement} \label{sec:action-refinement}
For routine subtasks such as walking, the robot can execute the selected expert's motion proposal directly. For subtasks that require precise manipulation or carry a high cost of failure, we introduce optional action refinement before execution. 

\vspace{0.15cm}
\noindent\textbf{Action Preview and Verification.}
For the current subgoal $g_i^s$, we preview the selected expert's motion by rolling it out in the world model for $M$ steps, starting from the estimated state $\widehat{s}_t$ and token history $q_{<t}$. At each step, the expert $\pi_i$ samples an FSQ token vector using the skill arguments, predicted state, and token history. The decoder maps the state and token vector to an action $a_{t+k}$, and the world model predicts the next state:
\begin{equation}
    \widehat{s}_{t+k+1} = f_w^{\mathrm{dyn}}(\widehat{s}_{t+k}, a_{t+k}),
    \qquad k=0,\ldots,M-1,
    \label{eq:action-preview}
\end{equation}
where $f_w^{\mathrm{dyn}}$ is the state-transition component of the world model. During the preview, we record the proposed FSQ token sequence $Q = \{q_{t+k}\}_{k=0}^{M-1}$, the corresponding decoded actions $A= \{a_{t+k}\}_{k=0}^{M-1}$, and the predicted state trajectory $S = \{\widehat{s}_{t+k+1}\}_{k=0}^{M-1}$.  We verify a candidate trajectory $S$ using:
\begin{equation}
    \operatorname{Pass}(S,g_i^s)
    = C(S,g_i^s) \land \operatorname{Complete}(S,g_i^s),
    \label{eq:preview-verification}
\end{equation}
where $C$ checks physical feasibility and subgoal-specific constraints, such as hand orientation, and $\operatorname{Complete}$ checks whether the predicted motion achieves $g_i^s$. If $S$ passes, the robot executes a short prefix of the original proposal and replans from the latest observation.

\vspace{0.15cm}
\noindent\textbf{Sparse token revision.}
If $S^0$ fails verification, the VLM receives the subgoal $g_i^s$ and the aligned token, action, and state sequences $(Q,A,S)$. 
In a single call, it proposes $N$ alternatives, each moving one FSQ scalar to the adjacent higher or lower valid level:
\begin{equation}
\begin{aligned}
    \{(\iota_n,\delta_n)\}_{n=1}^{N}
    &= \operatorname{VLM}(g_i,Q,A,S), \\
    Q^{n}_{\iota_n}
    &= Q_{\iota_n}+\delta_n,
    \qquad \delta_n\in\{-1,+1\}.
\end{aligned}
\label{eq:sparse-token-refinement}
\end{equation}
Here, $\iota_n$ identifies the scalar to edit, and $Q_{\iota_n}$ is its original level index.
We preview all $N$ candidates in parallel for $M$ steps using the same initial state and token history. After an edit, each rollout regenerates subsequent tokens and actions using its updated token history and predicted states.

If no single edit passes Eq.~\eqref{eq:preview-verification}, we repeat the procedure in Eq.~\eqref{eq:sparse-token-refinement}, allowing two scalar edits per candidate. 
If the planning time budget expires before any plan passes, we select the highest-scoring plan evaluated so far.

\vspace{-0.1cm}
\section{Hypothesis and Experiments}

We evaluate \ourmethod{} on an in-house humanoid with dexterous hands and a head-mounted RGB-D camera. GPT-6 Astra handles perception, planning, and optional action refinement. The iGPC motor experts run offboard and send commands over Wi-Fi. We train iGPC from scratch for whole-body control of this embodiment without relying on externally pretrained humanoid models~\cite{halo}.

\vspace{-0.2cm}
\subsection{Real-World Tasks}
\textbf{Hypothesis 1: simulation-trained skills enables real-world humanoid autonomy.}
For Loco-manipulation task, we evaluate four real-world tasks. The robot squats to pick up fruit from the floor (Squat and pick), moves an object from a shelf to a table near the user (Fetch and deliver), hands the user fruit from a table (Handover), and approaches a ball and lifts it with both hands (Bimanual ball pickup). We vary starting poses and target locations across ten trials per task. \ourmethod{} succeeds in 34 of 40 trials (85\%, Table~\ref{tab:real-world-tasks}).
Fig.~\ref{fig:fig1} shows four tasks on locomotion and dynamic tracking; the robot transitions smoothly from walking to running, autonomously chooses whether to climb or bypass a step based on its height, and follows reference motions for a backflip and a dance.

\begin{table}[t]
    \centering
    \caption{End-to-end task success on the physical humanoid.}
    \label{tab:real-world-tasks}
    \begin{tabular}{@{}lcc@{}}
        \toprule
        Task & Successful trials & Success rate \\
        \midrule
        Squat and pick       & 8/10 & 80\% \\
        Fetch and deliver    & 8/10 & 80\% \\
        Handover       & 10/10 & 100\% \\
        Bimanual ball pickup & 8/10 & 80\% \\
        \midrule
        Overall              & 34/40 & 85\% \\
        \bottomrule
    \end{tabular}
\end{table}

\subsection{Simulation SIMPLE Benchmark}

\textbf{Hypothesis 2: recombining learned skills enables zero-shot transfer to unseen tasks.}
We evaluated \ourmethod{} on five SIMPLE whole-body tasks using our in-house humanoid with parallel-jaw grippers. The controllers used a fixed skill library and observed robot and object states directly. We tuned task-phase parameters by cross-entropy search on four tasks, holding out bend-and-pick for zero-shot evaluation.
With ten trials per task at each randomization level (L0--L2), \ourmethod{} achieved 100\% success on each training task and 96.7\% (29/30) on bend-and-pick, yielding 99.3\% (149/150) overall. For $\Psi_0$~\cite{black2024pi_0}, DreamZero~\cite{ye2026dreamzero}, GR00T N1.6~\cite{groot}, and GPC~\cite{gpc}, Table~\ref{tab:simlulation} reports the mean of SIMPLE's published success rates across L0--L2~\citep{wei2026simple}.
    \vspace{-0.1cm}

\begin{table}[t]
\centering
\caption{Success rates (\%) on five selected SIMPLE tasks.}
\label{tab:simlulation}

\footnotesize
\setlength{\tabcolsep}{2pt}
\setlength{\aboverulesep}{0.7pt}
\setlength{\belowrulesep}{1pt}
\renewcommand{\arraystretch}{1.04}

\newcommand{\simpletaskhead}[2]{%
  \multicolumn{1}{c}{%
    \fontsize{7.6pt}{8.4pt}\selectfont\color{black!78}\bfseries
    \begin{tabular}{@{}c@{}}#1\\[-0.5pt]#2\end{tabular}}}

\begin{tabularx}{\columnwidth}{X*{5}{w{r}{2.3em}}}
\toprule[0.65pt]
\textcolor{black!78}{\textbf{Method}}
  & \simpletaskhead{Open trash}{can lid}
  & \simpletaskhead{Push office}{chair}
  & \simpletaskhead{Tabletop}{grasp}
  & \simpletaskhead{Walk and}{pick}
  & \simpletaskhead{Bend and pick}{\normalfont\itshape (zero-shot)} \\
\cmidrule(r{2.5pt}){1-5}\cmidrule(l{2.5pt}){6-6}
$\Psi_0$   & 41.7 & 88.3           & 93.3 & 86.7           & \textbf{100.0} \\
DreamZero  & 13.3 & 70.0           & 86.7 & \textbf{100.0} & 86.7 \\
GR00T N1.6 & 63.3 & \textbf{100.0} & 75.0 & 0.0            & 38.3 \\
GPC        & 0.0  & 86.7           & 16.7 & 0.0            & 0.0 \\
\addlinespace[0.7pt]
\rowcolor[HTML]{E4F1EE}
\textcolor[HTML]{205C55}{\textbf{\ourmethod{}}}
  & \textbf{100.0} & \textbf{100.0} & \textbf{100.0} & \textbf{100.0} & 96.7 \\
\bottomrule[0.65pt]
\end{tabularx}
\end{table}

\subsection{Optional Action Refinement}
\begin{figure}
    \centering
    \includegraphics[width=0.95\linewidth]{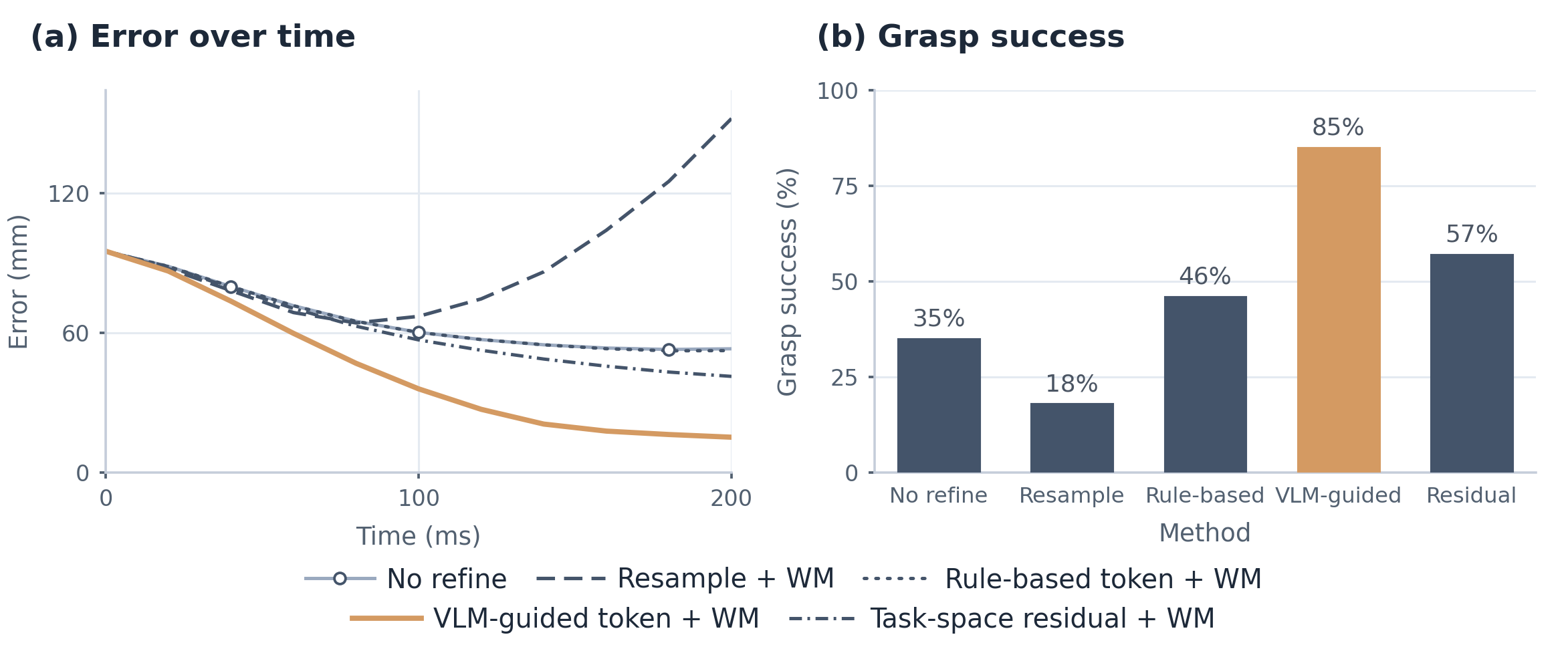}
      \vspace{-0.4cm}
    \caption{Action refinement for tabletop grasping in MuJoCo. (a) Hand-to-target distance over a 200 ms replay. (b) Illustrative grasp success rates for the same five methods.}
      \vspace{-0.4cm}
    \label{fig:fig4}
\end{figure}

\textbf{Hypothesis 3: action previews and refinement improve manipulation precision.}
We compare five strategies for tabletop grasping. \textbf{No refine} executes the expert's original motion. The other four use a world model (WM) to evaluate alternatives. \textbf{Resample + WM} samples new motions from the expert, while \textbf{Rule-based token + WM} edits motion tokens using fixed rules. In \textbf{VLM-guided token + WM}, a VLM selects a sparse token edit from the WM shortlist. \textbf{Task-space residual + WM} tests continuous corrections to the hand trajectory in Cartesian space.
In the 200\,ms replay shown in Fig.~\ref{fig:fig4}(a), the hand-to-target distance decreases steadily to 15.2\,mm with VLM-guided refinement, compared with a final distance of 53.1\,mm for direct execution. Fig.~\ref{fig:fig4}(b) shows our refinement successfully boosts grasp success rate.

\vspace{-0.1cm}
\section{Conclusion and Nextstep}

We introduce \ourmethod{}, a training-efficient framework for humanoid whole-body autonomy. A pretrained VLM interprets tasks, plans subtasks, and invokes motor experts through a common skill interface. Training these experts in a differentiable WM makes it efficient to build a motor skill library from scratch for a new humanoid embodiment. Training the shared motor backbone and its task-specific adapters takes approximately 100 A800 GPU-hours in simulation. 
Experiments with simulation benchmark and real-world tasks validate its effectiveness. 

Next step, we will evaluate diverse VLMs, improve inference efficiency, incorporate real-robot training data in world modeling, and extend our evaluation to a broader range of tasks in both simulation and real-world.

\bibliographystyle{plainnat}
\bibliography{references}

@article{black2024pi_0,
  title={A Vision-Language-Action Flow Model for General Robot Control},
  author={Black, Kevin and Brown, Noah and Driess, Danny and Esmail, Adnan and Equi, Michael and Finn, Chelsea and Fusai, Niccolo and Groom, Lachy and Hausman, Karol and Ichter, Brian and others},
  journal={arXiv preprint arXiv:2410.24164},
  year={2024}
}

@article{ye2026dreamzero,
  title={DreamZero: World action models are zero-shot policies},
  author={Ye, Seonghyeon and Ge, Yunhao and Zheng, Kaiyuan and Gao, Shenyuan and Yu, Sihyun and Kurian, G and Indupuru, S and Tan, YL and Zhu, C and Xiang, J and others},
  journal={arXiv preprint arXiv:2602.15922},
  volume={9},
  pages={15},
  year={2026}
}

@article{being0,
  author  = {Yuan, H. and Bai, Y. and Fu, Y. and Zhou, B. and Feng, Y. and Xu, X. and Zhan, Y. and Karlsson, B. F. and Lu, Z.},
  title   = {{Being-0}: A Humanoid Robotic Agent with Vision-Language Models and Modular Skills},
  journal = {arXiv:2503.12533},
  year    = {2025}
}

@article{kino,
  author  = {Chen, S. and Zargarbashi, F. and Cheng, J. and An, T. and Coros, S.},
  title   = {{KINO}: A Keyframe Interface for {VLM} Planning and Whole-Body Control in Humanoid Loco-Manipulation},
  journal = {arXiv:2609.18869},
  year    = {2026}
}

@article{cybowaiter,
  author  = {Ren, P. and Ge, H. and Qi, C. and Huang, C. and Li, H. and Zhao, J. and Chi, P. and Chen, K.},
  title   = {{Cybo-Waiter}: A Physical Agentic Framework for Humanoid Whole-Body Locomotion-Manipulation},
  journal = {arXiv:2603.10675},
  year    = {2026}
}

@article{frames,
  author  = {Periasami, A. V. and Luo, X. and Li, H. and Cheng, X.},
  title   = {{FRAMES}: Failure Recovery and Monitoring of Embodied Skills for Humanoid Loco-Manipulation},
  journal = {arXiv:2609.22538},
  year    = {2026}
}

@article{hitch,
  author  = {Lu, Q. and Liu, C. and Wang, X. and Cao, L. and Guo, Y. and Xu, M. and Chen, J.},
  title   = {{HITCH}: Teaching a Vision-Language Model to Operate a Humanoid through a Whole-Body Harness},
  journal = {arXiv:2611.08039},
  year    = {2026}
}

@article{latent_foresight,
  author  = {Dong, J. and Xiao, X. and Zhou, Y. and Yang, T. and Liu, X. and Zhang, L. and Chen, J. and Zhao, H. and Fu, Y. and Wei, Y. and others},
  title   = {Coordinating Humanoid Loco-Manipulation through Action-Conditioned Latent Foresight},
  journal = {arXiv:2611.04839},
  year    = {2026}
}

@article{pgx,
  author  = {Lu, K. and Ma, C. and Havoutis, I.},
  title   = {{PGX}: Physically Grounded Execution for Long-Horizon Humanoid Loco-Manipulation},
  journal = {arXiv:2611.26596},
  year    = {2026}
}

@inproceedings{gpc,
  author    = {Shi, Y. and Jiang, Y. and Tessler, C. and Peng, X. B.},
  title     = {{GPC}: Large-Scale Generative Pretraining for Transferable Motor Control},
  booktitle = {ACM SIGGRAPH},
  year      = {2026}
}

@inproceedings{supermimic,
  author    = {Liao, Q. and Shao, Y. and Long, J. and Zakka, K. and Horowitz, R. and Abbeel, P. and Sreenath, K.},
  title     = {{SuperMimic}: Scaling Humanoid Whole-Body Control with One Differentiable World Model},
  booktitle = {CoRL},
  year      = {2026}
}

@article{predictive,
  author  = {Qi, H. and Yin, H. and Zhu, A. and Du, Y. and Yang, H.},
  title   = {Inference-Time Enhancement of Generative Robot Policies via Predictive World Modeling},
  journal = {IEEE Robot. Autom. Lett.},
  year    = {2026}
}

@inproceedings{fsq,
  author    = {Mentzer, F. and Minnen, D. and Agustsson, E. and Tschannen, M.},
  title     = {Finite Scalar Quantization: {VQ-VAE} Made Simple},
  booktitle = {ICLR},
  year      = {2024}
}

@article{sonic,
  author  = {Luo, Z. and Yuan, Y. and Wang, T. and Li, C. and Casta{\~n}eda, F. and Chen, S. and Cao, Z.-A. and Li, J. and Minor, D. and Ben, Q. and others},
  title   = {{SONIC}: Supersizing Motion Tracking for Natural Humanoid Whole-Body Control},
  journal = {Science Robotics},
  volume  = {11},
  number  = {117},
  pages   = {eaed4592},
  year    = {2026}
}

@article{halo,
  author  = {Hu, S. and Abuduweili, A. and Meng, Y. and Liu, S. and Leboutet, Q. and Chen, C. and M{\"u}ller, M. and Koltun, V.},
  title   = {Perceptive Humanoid Motion from Simulation},
  journal = {arXiv:2611.06908},
  year    = {2026}
}

@misc{helix02,
  author       = {{Figure AI}},
  title        = {Introducing {Helix 02}: Full-Body Autonomy},
  howpublished = {Technical blog},
  month        = jan,
  year         = {2026}
}

@article{kimodo,
  author  = {Rempe, D. and Petrovich, M. and Yuan, Y. and Zhang, H. and Peng, X. B. and Jiang, Y. and Wang, T. and Iqbal, U. and Minor, D. and de Ruyter, M. and others},
  title   = {{Kimodo}: Scaling Controllable Human Motion Generation},
  journal = {arXiv:2603.15546},
  year    = {2026}
}

@article{groot,
  author  = {{NVIDIA}},
  title   = {{GR00T N1}: An Open Foundation Model for Generalist Humanoid Robots},
  journal = {arXiv:2503.14734},
  year    = {2025}
}

@inproceedings{dreamcontrol,
  author    = {Kalaria, D. and Harithas, S. S. and Katara, P. and Kwak, S. and Bhagat, S. and Sastry, S. and Sridhar, S. and Vemprala, S. H. and Kapoor, A. and Huang, J. C.-K.},
  title     = {{DreamControl}: Human-Inspired Whole-Body Humanoid Control for Scene Interaction via Guided Diffusion},
  booktitle = {ICRA},
  year      = {2026}
}

@article{extreme_rgmt,
  author  = {Ma, Y. and Yu, H. and Guo, K. and Lv, C. and Mao, Z. and Xing, B. and Ren, X. and Zheng, D.},
  title   = {{Extreme-RGMT}: Continual Learning of Highly Dynamic Skills for Robust Generalist Humanoid Control},
  journal = {arXiv:2607.20110},
  year    = {2026}
}

@article{wei2026simple,
  title   = {{SIMPLE}: Simulation-Based Policy Learning and Evaluation for Humanoid Loco-manipulation},
  author  = {Wei, Songlin and Ni, Zhenhao and Liu, Jie and Zhao, Zhenyu
             and Ye, Junjie and Jing, Hongyi and Xia, Junkai and Liu, Xiawei
             and Leong, Michael and Heng, Liang and Huang, Di and Wang, Yue},
  journal = {arXiv preprint arXiv:2606.08278},
  year    = {2026}
}

@article{humanoidvla,
  author  = {Pengxiang Ding and Jianfei Ma and Xinyang Tong and Binghong Zou and Xinxin Luo and Yiguo Fan and Ting Wang and Hongchao Lu and Panzhong Mo and Jinxin Liu and Yuefan Wang and Huaicheng Zhou and Wenshuo Feng and Jiacheng Liu and Siteng Huang and Donglin Wang},
  title   = {{Humanoid-VLA}: Towards Universal Humanoid Control with Visual Integration},
  journal = {arXiv preprint arXiv:2502.14795},
  year    = {2025},
  url     = {https://arxiv.org/abs/2502.14795}
}

@article{champ,
  author  = {Lijun Han and Muyuan Ma and Zichen Wang and Siyuan Liu and Yuxi Liu and Yutong Wang and Bohao Zhang and Heng Zhou and Wei Sui},
  title   = {{CHAMP}: Coordinated Humanoid Loco-Manipulation with Whole-Body Motion Priors},
  journal = {arXiv preprint arXiv:2611.30449},
  year    = {2026},
  url     = {https://arxiv.org/abs/2611.30449}
}

@inproceedings{psi0,
  author    = {Songlin Wei and Hongyi Jing and Boqian Li and Zhenyu Zhao and Jiageng Mao and Zhenhao Ni and Sicheng He and Sheng Zang and Xiawei Liu and Kaidi Kang and Jie Liu and Weiduo Yuan and Marco Pavone and Di Huang and Yue Wang},
  title     = {{$\Psi_0$}: An Open Foundation Model Towards Universal Humanoid Loco-Manipulation},
  booktitle = {Proceedings of Robotics: Science and Systems},
  year      = {2026},
  doi       = {10.15607/RSS.2026.XXII.021},
  url       = {https://roboticsproceedings.org/rss22/p021.html}
}
\end{document}